RESEARCH | Article in Press

# A clinically conditional deep learning model for predicting histological subtypes of pituitary neuroendocrine tumors from hematoxylin-eosin whole-slide images

**Aiping Zheng · Run Lin · Caiqi Chen · Xijin Hua · Hualiang Xiao · Lianhua Zhao**

## Abstract

**Background** Histological subtype classification of pituitary neuroendocrine tumors is important for prognostic assessment and therapeutic decision-making. However, current subtype classification relies heavily on extensive immunohistochemistry, which can be time-consuming, costly, and tissue-consuming. We aimed to develop a clinically conditional deep learning model that integrates routinely available clinical features with hematoxylin-eosin-stained whole-slide images to predict five subtypes of pituitary neuroendocrine tumors.

**Methods** To address the histomorphologic characteristics of pituitary neuroendocrine tumors, we designed an automatic pathology-informed patch selection strategy focusing on diagnostically relevant tumor regions, and applied a masking strategy to simulate missing clinical features. Model performance was evaluated using ensemble inference from five cross-validated models on an internal test set and a temporal and external validation set. Models were assessed by accuracy, sensitivity, specificity, predictive values, and area under the receiver operating characteristic curve, with 95% confidence intervals. Paired DeLong and McNemar tests were used to compare models, with $P < 0.05$ considered significant. Attention heatmaps were visualized for interpretability.

**Results** On the internal hold-out test set, the clinically conditional model achieved an overall accuracy of 91.8% and an area under the receiver operating characteristic curve (AUC) of 0.934, outperforming the unimodal WSIs model (accuracy, 87.3%; AUC, 0.905; $P < 0.05$). On the temporal and external validation set, the clinically conditional model achieved an overall accuracy of 86.9% and an AUC of 0.901, also surpassing the unimodal model based only on WSIs (accuracy, 84.6%; AUC, 0.868; $P < 0.05$). Interpretability analyses showed that model attention was concentrated in morphologically meaningful regions and that the decision process was similar to recognized pathological features of individual PitNETs subtypes.

**Conclusions** These preliminary findings suggest that integrating clinical feature with histopathology may better simulate the comprehensive reasoning process of pathologists in routine diagnoses. This exploratory approach could potentially serve as a supplementary decision-support tool to facilitate ancillary test prioritization, optimize diagnostic workflow, and improve resource allocation, particularly in resource-constrained settings.

Aiping Zheng and Run Lin share first authorship.

## Introduction

Pituitary neuroendocrine tumors (PitNETs) arise from adenohypophyseal cells and account for more than 90% of primary tumors in the sellar region [1]. According to the 2022 World Health Organization (WHO) Classification of Endocrine and Neuroendocrine Tumors, PitNETs can be classified into five types based on the expression of transcription factors: PIT1(pituitary-specific transcription factor 1)-lineage PitNETs, TPIT (T-box transcription factor TBX19)-lineage PitNETs, SF1(steroidogenic factor 1)-lineage PitNETs, plurihormonal tumor, and null cell tumor [2]. Most PitNETs are benign, grow slowly for many years, and have a low recurrence rate following complete surgical resection [3]. However, approximately 7 ~ 35% are clinically aggressive and may occur metastasis leading to premature death in patients [4–7]. The biologic behaviors and clinical manifestations of PitNETs vary from their types. For instance, immature PIT1-lineage tumors tend to be clinically aggressive, and present large unresectable tumors [2]. Therefore, accurate classification of PitNETs according to the expression of transcription factors is central to current clinical diagnostic and therapeutic standards and is critical for prognostic assessment and treatment guidance [8].

At present, the diagnosis of PitNETs requires extensive immunohistochemistry [9]. Under ideal conditions, all PitNETs should be stained for transcription factors (PIT1, TPIT, SF1) and hormones (ACTH, GH, PRL, TSH, FSH, LH) [10, 11]. Extensive immunohistochemistry faces substantial challenges in clinical practice, as it is time-consuming, costly, and relies on large amounts of tissues obtained through invasive surgery [2]. These limitations are particularly pronounced in resource-limited or remote healthcare settings and in cases involving insufficient tissue availability or small biopsy specimens [12].

As a leading paradigm in artificial intelligence, deep learning enables the automatic learning and extraction of complex, hierarchical features from large-scale image datasets [13]. It has shown great potential in medical image analysis and clinical decision support [14]. To date, deep learning models have been widely used in tumor detection, classification, molecular subtype prediction and prognosis evaluation [15–17]. Previous studies have made some progress in predicting the subtypes of PitNETs by using unimodal data, such as MRI-based radiomics or pathomics [18–21]. However, these unimodal approaches are inherently constrained by the limited informational scope of a single data modality, restricting their capacity to capture the multidimensional heterogeneity of tumors across morphological, functional, and clinical phenotypic domains. In real-world clinical settings, clinical practitioners, when making diagnostic and therapeutic decisions for PitNETs, typically need to consider multiple sources of information rather than relying solely on pathomics. Clinical information can enhance the understanding of a patient’s overall health, offering comprehensive context for predictions related to tumor detection, subtyping, prognosis, and other clinical assessments [22]. It bridges the gap between morphological and functional features, overcomes the performance limitations of single-modal models, and aligns more closely with real-world diagnostic workflows. This integration elevates the artificial intelligence model into an intelligent auxiliary diagnostic system that can be directly applied to clinical decision-making [23]. For the specific clinicopathological features of PitNETs, predictive deep learning models established by integrating clinical characteristics and pathomics may achieve more accurate and interpretable subtype classification. Moreover, in current research, the integration of clinical information usually relies on the assumption of structured and complete data records. Models built on this premise often fail or degrade substantially in the presence of missing values, thereby limiting their generalizability [24]. To better address clinical needs, models capable of handling incomplete and heterogeneous clinical data flexibly must also be developed.

In this study, we developed a clinically conditional deep learning model to predict the histological subtypes of PitNETs by integrating clinical features and histopathological whole image (WSIs) of tumor slides into the framework. To simulate clinically conditions of missing data, we applied a masking strategy at both the feature and group levels. This strategy improves robustness to missing data and distribution shifts while reducing reliance on specific clinical variables. We further proposed a PitNETs-specific patch selection pipeline based on tumor histopathology to identify informative patches for deep learning. This strategy accelerates WSIs processing while preserving diagnostically relevant information. To assess the model’s generalizability, we then evaluated it using an internal hold-out dataset and an independent temporal and external multicenter validation dataset. And clinical feature ablation analyses were subsequently performed to assess the contribution of different clinical data. In addition, interpretability analyses and visualization were performed, providing evidence for the transparency and applicability of the proposed model. The overall workflow is illustrated in Fig. 1. By enabling the prediction of PitNETs subtypes from routine hematoxylin-eosin (H&E) stained slides, this model offered a rapid, cost-effective, and tissue-sparing approach. It presented a potentially useful tool for the standardized classification of PitNETs and may contribute to the precise diagnosis and individualized management of patients in the context of precision medicine.

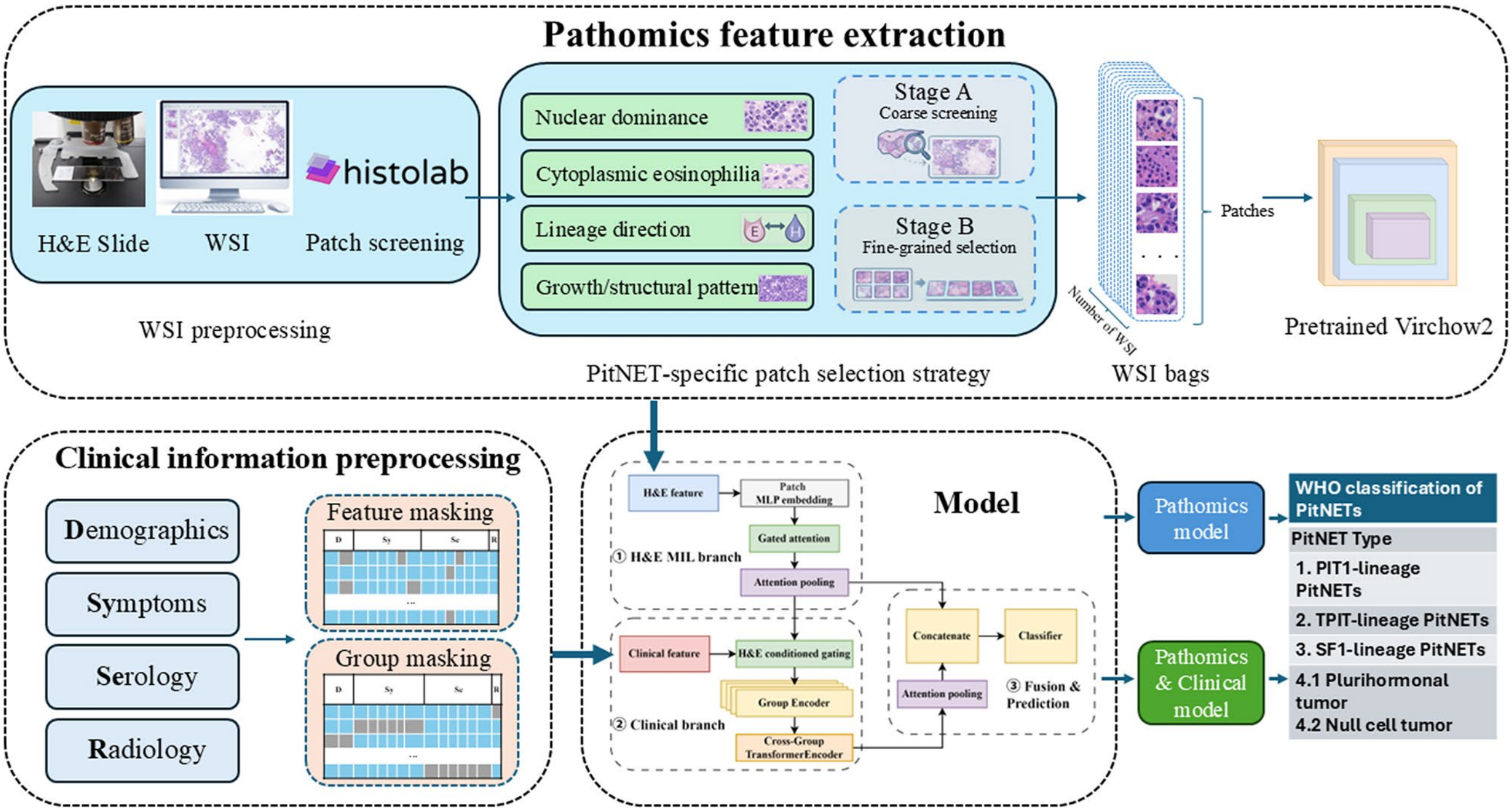

**Fig. 1** Workflow of the study. Overview of the clinically conditional deep learning framework for PitNETs subtype classification. H&E stained WSIs undergo a two-stage, task-oriented patch selection procedure, comprising coarse background removal and fine-grained screening based on PitNETs-relevant histomorphological features, followed by feature extraction using a pretrained pathology foundation model (Virchow2). In parallel, structured clinical information (demographics, symptoms, serology, and radiology) are processed with feature- and group-level random masking to simulate real-world missingness. The model adopts a dual-branch architecture with clinically conditioned multiple instances learning for WSIs and a dedicated clinical feature encoder. Representations are integrated via cross-group attention, and the final model outputs WHO defined PitNETs subtype predictions. PitNETs, pituitary neuroendocrine tumors; H&E, hematoxylin–eosin; WSIs, whole-slide images; WHO, World Health Organization; PIT1, pituitary-specific transcription factor 1; TPIT, T-box transcription factor TBX19; SF1, steroidogenic factor 1

# Methods

## Study design and participants

This is a retrospective, real-world, multicenter observational study. The study included individuals diagnosed with PitNETs who had undergone surgical resection across three medical institutions. On the internal dataset, the study included 446 patients diagnosed with PitNETs at the Army Medical Center of PLA (Daping Hospital) between January 2018 and December 2024. A total of 481 H&E-stained histopathological slides were collected. All diagnoses were established in accordance with the criteria of the 2022 WHO Classification of Endocrine and Neuroendocrine Tumors. All H&E-stained slides were prepared by experienced histotechnologists following a standardized processing protocol and were independently evaluated by pathologists. The inclusion criteria were as follows: (1) a definitive pathological diagnosis of PitNETs with available histopathological images or formalin-fixed, paraffin-embedded tissue blocks; (2) documented expression status of PIT1, TPIT, and SF1; and (3) availability of relevant clinical data. The exclusion criteria were as follows: (1) ambiguous pathological diagnosis; (2) indeterminate expression status of PIT1, TPIT, or SF1; (3) histological slides of insufficient quality for analysis; and (4) absence of clinical variables required to construct a complete clinical input vector. A detailed flowchart of the study, including inclusion and exclusion criteria, is presented in Fig. 2a. An independent validation dataset was also established, including a temporal validation cohort and two external validation cohorts. The temporal validation cohort included cases collected at the same institution one year after the development cohort, with no overlap between the two cohorts. The external validation cohorts included cases from two additional institutions: Southwest Hospital and the Affiliated Traditional Chinese Medicine Hospital of Southwest Medical University. The detailed independent composition of the validation dataset is shown in Fig. 2b. This study was approved by the Ethics Committee of the Army Medical Center of PLA (Daping Hospital) and adhered to the principles of the Declaration of Helsinki (IRB No: 2025-23). The study has been registered with the Chinese Medical Research Registration and Filing System (registration number: MR-50-25-017899, registration date: 2025-03-03). The requirement for informed consent was waived because the study used de-identified data.

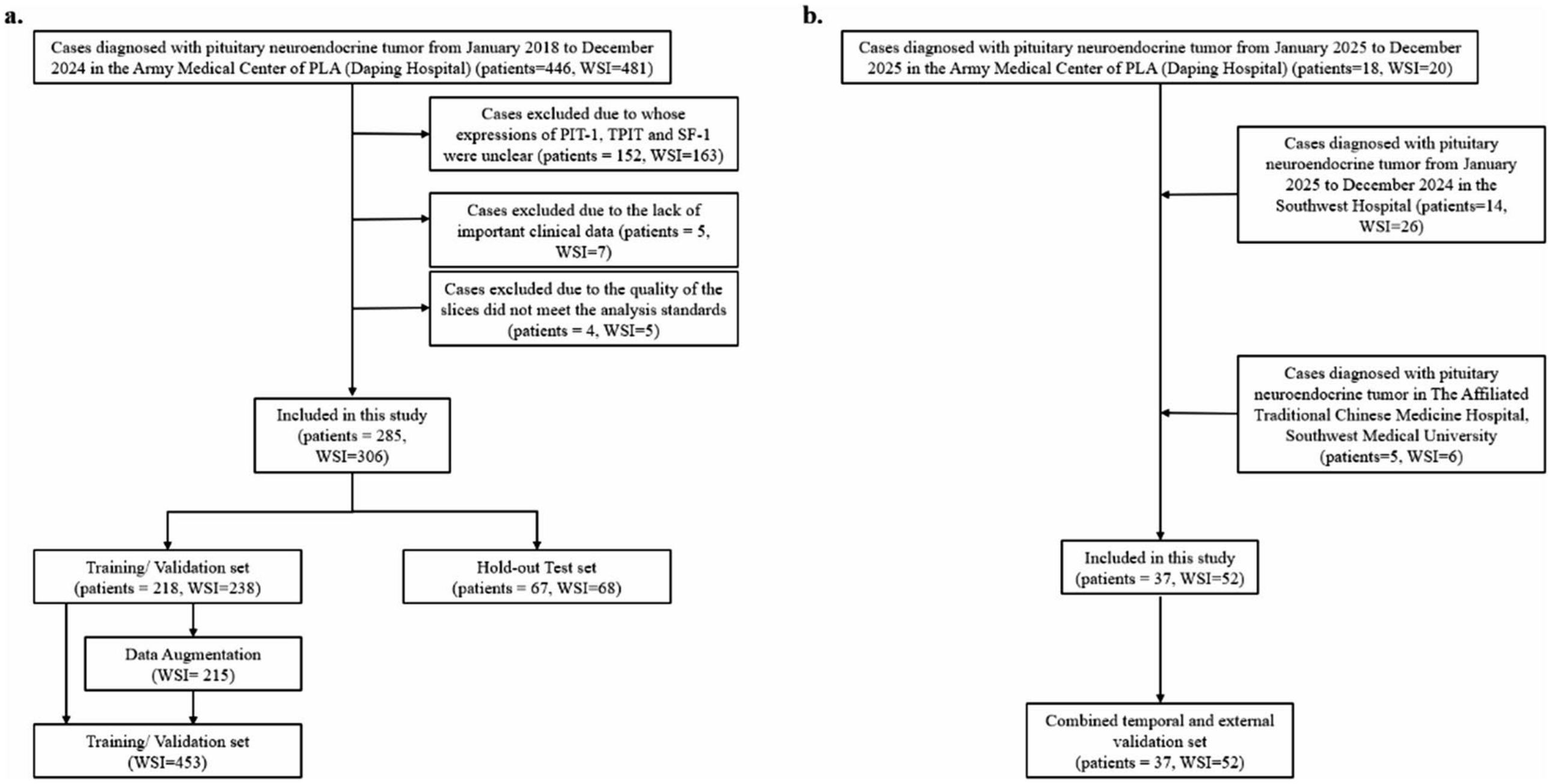

**Fig. 2** Patient selection flowchart. Abbreviations: WSIs, Whole slide images

## Sample preparation and preprocessing of clinical information

H&E-stained glass slides were digitized at 20× magnification using the SQS-120Pro ultra-high-throughput fully automated pathology slide scanner (Teksqray Technology, Shenzhen, China) and the KF-PRO-005-EX digital pathology slide scanner (KFBIO, Ningbo, China). WSIs were acquired and converted into SVS format for downstream analysis. Comprehensive clinicopathological data were collected for each patient, including gender, age, symptoms, serology and radiology (tumor diameter). Complete case selection and missingness simulation were two separate procedures. During cohort construction, cases missing any prespecified clinical variable required to construct the clinical input vector were excluded. Therefore, no missing clinical values were retained in the development or validation datasets. After cohort construction, masking strategy was applied. Feature level masking randomly masked individual predictors, whereas group level masking randomly masked one of four clinical domains: demographic characteristics, clinical symptoms, serum hormone levels or radiological findings. The masking procedure was used as a regularization strategy to reduce excessive dependence on individual predictors or clinical domains. Together, these strategies enhance the model’s robustness and generalization to missing data and distribution shifts, reduce sensitivity to the availability of specific clinical fields, and thus achieve more stable predictive performance in real-world clinical applications. In this study, we prioritized patient privacy and data security. All data were thoroughly de-identified in accordance with strict ethical review and security protocols before being used for model development.

## WSIs preprocessing

To efficiently and robustly extract discriminative local tissue regions that were closely associated with PitNETs from WSIs, we developed a completely new two-stage, multi-scale, tissue-aware WSIs preprocessing and candidate region selection framework. A total of 306 WSIs underwent preprocessing. The overall workflow is illustrated in Fig. 1, with a focus on the pathomics feature extraction component.

In the first stage, tissue regions were localized from low-resolution WSIs. Background artifacts were removed using Otsu thresholding, followed by hole filling to generate continuous and reliable tissue masks [25]. A normalized Euclidean distance transform was then computed on the tissue mask to characterize the spatial position of each pixel from tissue boundaries toward the core [26]. At low magnification, candidate patches were extracted using a regular sliding-window strategy [27]. For each candidate patch, lightweight grayscale- and gradient-based features, including mean intensity, intensity standard deviation, Sobel edge response, and Laplacian variance, were computed to rapidly assess local structural complexity [28]. Background regions and low-information patches were filtered using quantile-based thresholds [29]. A composite score integrating gradient and high-frequency responses was subsequently constructed, and only the top-ranked candidate patches were retained for the next stage. This design substantially reduced the overall computational cost associated with high-resolution feature extraction.

In the second stage, fine-grained histological features with explicit pathological relevance were extracted from the selected regions at high magnification. First, nuclear and cytoplasmic staining information was decoupled using Hematoxylin–Eosin–3,3′-Diaminobenzidine color space transformation. The intensities of the H&E channels, as well as their relative ratios, were computed to characterize nuclear dominance and cytoplasmic eosinophilia, respectively [30]. These features correspond to lineage-specific intranuclear differentiation states driven by transcription factors in PitNETs and to cytoplasmic protein abundance associated with hormone synthesis and secretion. Texture features derived from local entropy, gradient responses, and gray-level co-occurrence matrices were further incorporated to capture tumor growth and structural patterns [31]. Such features model differences in tissue-level organization and architectural complexity across PitNETs subtypes, which are closely linked in pathological practice to immunohistochemical classification and biological behavior. In addition, adaptive thresholding was applied to the hematoxylin channel to segment cell nuclei, and nuclear density was estimated to quantitatively reflect local cellularity and crowding, thereby complementing the characterization of tumor cellular composition [32].

Finally, a hierarchical diversity-aware sampling strategy was employed. Candidate patches were stratified according to spatial location and key histological features, and farthest-point sampling was performed within each stratum to maximize coverage of the feature space. This strategy preserved morphological and lineage-related heterogeneity relevant to PitNETs subtyping while maintaining a fixed sampling budget. Ultimately, a fixed number (100 patches per WSIs) of high-resolution tissue patches were selected as inputs for downstream deep feature extraction and modeling.

To determine the optimal number of tissue patches (K) for representing global histological characteristics within each WSIs, we systematically evaluated the trade-off between feature stability and feature space coverage. Stability was quantified using cosine similarity of deep feature representations, whereas coverage was assessed by the k-center–based covering radius in the feature space [33]. The optimal value was identified at the inflection point where gains in stability saturated and marginal improvements in coverage diminished, leading to the selection of $K = 100$.

All morphological features were extracted automatically, without manual annotation. A tissue mask was generated from a low-resolution thumbnail to remove background regions, and candidate patches were filtered based on grayscale intensity, intensity variation, and Sobel- and Laplacian-based sharpness [34]. Retained patches were characterised using H&E stain-deconvolution features, image entropy, GLCM texture measures, and a haematoxylin-based nuclear-area fraction as a proxy for cellularity [35]. Spatial heterogeneity was represented by patch location within the tissue mask, while feature diversity was assessed using farthest-point sampling [36]. No manual annotations at the patch, ROI, or nuclear level were used. Full details are provided in Supplementary Text S1.

## Data augmentation and feature extraction

Building upon the original collection of WSIs tissue patches, we further constructed an augmented dataset to enhance the model’s robustness. Unlike conventional pixel-level image augmentation techniques [37], we adopted a WSIs-level resampling strategy that preserves histological semantic consistency while generating tissue patch sets that are spatially and morphologically complementary to the original samples [38].

Specifically, the generation of augmented data strictly followed the same candidate region extraction and multi-scale feature modeling pipeline as used for the original dataset. To ensure effective differentiation from the original samples, spatial coordinates of previously selected patches were explicitly excluded during sampling. In addition, an independent random seed was assigned to each WSIs, and a randomly initialized farthest point sampling scheme was employed within the multi-level stratified feature sampling framework [39]. This design maintains full reproducibility of the sampling process while deliberately inducing shifts in the sampling trajectory within the feature space, thereby enabling broader coverage of tissue morphologies that were insufficiently represented in the original data. Importantly, the augmented dataset remains subject to the same stratification constraints as the original dataset, thereby minimizing the risk of introducing lineage- or spatial-distribution biases.

In total, 521 WSIs patch bags were used for feature extraction. Representations were obtained using the Virchow2 vision transformer model, which had been pretrained on large-scale histopathological image datasets [40]. As a result, each case was represented as a fixed-size feature matrix of dimensions $100 \times 1280$, providing a consistent and comparable input representation for subsequent classification and modeling tasks.

## Model construction and training

We developed a clinically conditional multi-instance learning framework that integrates H&E histopathological features with clinical features for PitNETs (Fig. 1**)**. Patch-level features extracted from each WSIs were treated as instances and aggregated into a slide-level representation using gated attention. Clinical information was incorporated through an WSIs-conditioned gating mechanism to enable joint modeling of histological and clinical features. The framework supports both WSIs-only and WSIs integrated with clinical features inference. Detailed model structure is provided in the Supplementary Text. S2.

The dataset was split into training/validation (80%) and test (20%) sets. Data augmentation and five-fold cross-validation were applied to the training/validation set [18]. Hyperparameters were optimized using Optuna [41]. Models were trained using the AdamW optimizer with a learning rate of $1.5 \times 10^{-4}$ and a weight decay of $1.5 \times 10^{-7}$, with dropout and early stopping to reduce overfitting [42]. Detailed hyperparameters are provided in the Supplementary Text. S3. All experiments were implemented in Python 3.11 using PyTorch and conducted on a workstation with an AMD Ryzen 9 7950X CPU and an NVIDIA GeForce RTX 5080 GPU.

## Model evaluation

Model performance was evaluated on a hold-out set and a multicentre combined validation set, neither of which was used for model training, hyperparameter optimisation, or checkpoint selection. Model development employed patient-grouped, stratified five-fold cross-validation to prevent specimens from the same patient from being assigned to both training and validation folds. Within each fold, the checkpoint with the lowest validation cross-entropy loss was retained. For evaluation, class probabilities generated by the five-fold-specific models were averaged to obtain the final ensemble prediction.

To determine whether the performance of the WSIs-clinical model was predominantly driven by H&E morphology or subtype-associated clinical information, we conducted a systematic ablation analysis. All H&E-based experiments used the same backbone, optimisation settings, data partitions, and evaluation procedure; only the included clinical variables differed. Clinical-only multilayer perceptron and multinomial logistic regression models were included as reference models. Endocrine variables comprised PRL, GH, ACTH, FSH/LH, TSH, and no hormone hypersecretion. Non-endocrine variables comprised demographic characteristics, clinical symptoms, and tumor diameter. Complete-feature, feature-group removal, and feature-group-only configurations were evaluated.

## Statistical analysis and data visualization

Model performance was evaluated on an independent test set using ensemble inference across five cross-validated models trained under same settings to enhance prediction stability. Classification performance was assessed using accuracy, sensitivity, specificity, positive predictive value (PPV), negative predictive value (NPV), and the area under the receiver operating characteristic curve (AUC). Performance estimates were reported with 95% confidence intervals (CI). For multiclass classification, metrics were computed for each PitNETs subtype and additionally summarized at the overall model level. As both models were evaluated on the same test cases, paired statistical tests were used. AUCs were compared using the DeLong test [43], and classification outcomes using McNemar’s test [44]. Continuous metrics were compared using a paired *t*-test or Wilcoxon signed-rank test, as appropriate. A $P < 0.05$ was considered statistically significant. Misclassification patterns among subtypes were examined using confusion matrices. Model interpretability was assessed by visualizing attention-based heatmaps, highlighting histological regions contributing to the model’s predictions.

All performance metrics were evaluated at the WSI level. Each WSI was treated as an independent sample, and for patients contributing multiple WSIs, the corresponding clinical and pathological labels were uniformly assigned to each WSI. No patient-level prediction aggregation was performed.

# Result

## Patient baseline characteristics

From January 2018 to December 2024, 285 patients were selected from 446 patients (WSIs = 481) according to the inclusion and exclusion criteria to constitute the internal dataset. A detailed flowchart of the study, including the inclusion and exclusion criteria, is presented in Fig. 2a. Among these patients, 218 patients (WSIs = 238) were randomly allocated to the internal training set and validation set, while the remaining 67 patients (WSIs = 68) constituted the internal hold-out test set. The detailed clinical characteristics of the 285 patients with PitNETs are shown in Table 1.

To assess model generalisability, we formed a combined validation set including a temporal validation cohort and two external validation cohorts. The temporal validation cohort included 18 patients (20 WSIs) treated at the Army Medical Center of PLA (Daping Hospital) between January and December 2025, with no temporal overlap with the development cohort. The external validation cohorts comprised 14 patients (26 WSIs) from Southwest Hospital, Third Military Medical University, and 5 patients (6 WSIs) from the Affiliated Traditional Chinese Medicine Hospital of Southwest Medical University. Overall, the combined validation set included 37 patients with PitNETs and 52 WSIs. Its composition is shown in Fig. 2b, and the corresponding clinical characteristics are presented in Table 2.

**Table 1** The basic characteristics for pituitary neuroendocrine tumors (PitNETs). (Internal hold-out dataset)

| | PIT1 ($n = 55$) | TPIT ($n = 45$) | SF1 ($n = 57$) | Null cell ($n = 49$) | Pluri ($n = 79$) | Total ($n = 285$) | *P*-value |
|---|---|---|---|---|---|---|---|
| **Gender** | | | | | | | |
| Male | 31 (56.4%) | 9 (20.0%) | 36 (63.2%) | 20 (40.8%) | 34 (43.0%) | 130 (45.6%) | < 0.001 |
| Female | 24 (43.6%) | 36 (80.0%) | 21 (36.8%) | 29 (59.2%) | 45 (57.0%) | 155 (54.4%) | < 0.001 |
| **Age(years)** | 40.9 ± 13.1 | 48.0 ± 9.9 | 53.9 ± 12.8 | 57.2 ± 12.8 | 50.4 ± 12.6 | 50.0 ± 13.4 | < 0.001 |
| **Symptoms** | | | | | | | |
| Visual disorder | 23 (41.8%) | 25 (55.6%) | 35 (61.4%) | 32 (65.3%) | 38 (48.1%) | 153 (53.7%) | 0.085 |
| Headache/ Dizziness | 17 (30.9%) | 19 (42.2%) | 20 (35.1%) | 22 (44.9%) | 31 (39.2%) | 109 (38.2%) | 0.601 |
| Amenorrhea/galactorrhea | 6 (10.9%) | 2 (4.4%) | 2 (3.5%) | 2 (4.1%) | 4 (5.1%) | 16 (5.6%) | 0.439 |
| Acromegaly | 10 (18.2%) | 1 (2.2%) | 0 (0.0%) | 0 (0.0%) | 16 (20.3%) | 27 (9.5%) | < 0.001 |
| Physical examination findings | 4 (7.3%) | 5 (11.1%) | 9 (15.8%) | 1 (2.0%) | 10 (12.7%) | 29 (10.2%) | 0.159 |
| Other symptoms | 4 (7.3%) | 1 (2.2%) | 3 (5.3%) | 1 (2.0%) | 5 (6.3%) | 14 (4.9%) | 0.632 |
| **Serology** | | | | | | | |
| Prolactin | 34 (61.8%) | 15 (33.3%) | 20 (35.1%) | 18 (36.7%) | 11 (13.9%) | 98 (34.4%) | < 0.001 |
| Growth hormone | 19 (34.5%) | 0 (0.0%) | 1 (1.8%) | 1 (2.0%) | 18 (22.8%) | 39 (13.7%) | < 0.001 |
| Adrenocorticotropic hormone | 0 (0.0%) | 2 (4.4%) | 0 (0.0%) | 1 (2.0%) | 2 (2.5%) | 5 (1.8%) | 0.381 |
| Follicle-stimulating hormone/ luteinizing hormone | 1 (1.8%) | 0 (0.0%) | 5 (8.8%) | 1 (2.0%) | 1 (1.3%) | 8 (2.8%) | 0.045 |
| Thyroid-stimulating hormone | 2 (3.6%) | 1 (2.2%) | 0 (0.0%) | 0 (0.0%) | 4 (5.1%) | 7 (2.5%) | 0.264 |
| No hormone hypersecreting | 10 (18.2%) | 29 (64.4%) | 33 (57.9%) | 28 (57.1%) | 49 (62.0%) | 149 (52.3%) | < 0.001 |
| **Radiology (Tumor diameter)** | | | | | | | |
| Giant adenoma (>4 cm) | 4 (7.3%) | 8 (17.8%) | 6 (10.5%) | 9 (18.4%) | 8 (10.1%) | 35 (12.3%) | |
| Macroadenomas (1 ~ 4 cm) | 49 (89.1%) | 34 (75.6%) | 48 (84.2%) | 40 (81.6%) | 68 (86.1%) | 239 (83.9%) | |
| Microadenomas (<1 cm) | 2 (3.6%) | 2 (4.4%) | 0 (0.0%) | 0 (0.0%) | 3 (3.8%) | 7 (2.5%) | |
| Unknown | 0 (0.0%) | 1 (2.2%) | 3 (5.3%) | 0 (0.0%) | 0 (0.0%) | 4 (1.4%) | |
| Max tumor diameter (cm) | 2.5 ± 1.2 | 3.0 ± 1.7 | 2.9 ± 1.0 | 3.2 ± 1.2 | 2.5 ± 1.1 | 2.7 ± 1.3 | 0.005 |

Data are n (%), mean ± SD, or n (%) as appropriate

PIT1, pituitary-specific transcription factor 1; TPIT, T-box transcription factor TBX19; SF1, steroidogenic factor 1

**Table 2** The basic characteristics for pituitary neuroendocrine tumors (PitNETs). (Validation dataset)

| | PIT1 ($n=10$) | TPIT ($n=6$) | SF1 ($n=10$) | Null cell ($n=5$) | Pluri ($n=6$) | Total ($n=37$) | *P*-value |
| --- | --- | --- | --- | --- | --- | --- | --- |
| **Gender** | | | | | | | |
| Male | 4 (40.0%) | 1 (16.7%) | 7 (70.0%) | 2 (40.0%) | 3 (50.0%) | 17 (45.9%) | 0.325 |
| Female | 6 (60.0%) | 5 (83.3%) | 3 (30.0%) | 3 (60.0%) | 3 (50.0%) | 20 (54.1%) | 0.325 |
| **Age(years)** | 46.6±14.8 | 48.5±15.1 | 59.7±8.5 | 60.2±5.6 | 51.5±6.1 | 53.1±12.2 | 0.066 |
| **Symptoms** | | | | | | | |
| Visual disorder | 1 (10.0%) | 3 (50.0%) | 3 (30.0%) | 2 (40.0%) | 1 (16.7%) | 10 (27.0%) | 0.423 |
| Headache/ Dizziness | 2 (20.0%) | 1 (16.7%) | 5 (50.0%) | 5 (100.0%) | 1 (16.7%) | 14 (37.8%) | 0.014 |
| Amenorrhea /Galactorrhea | 1 (10.0%) | 0 (0.0%) | 0 (0.0%) | 0 (0.0%) | 0 (0.0%) | 1 (2.7%) | 0.596 |
| Acromegaly | 4 (40.0%) | 0 (0.0%) | 0 (0.0%) | 0 (0.0%) | 3 (50.0%) | 7 (18.9%) | 0.021 |
| Physical examination findings | 2 (20.0%) | 1 (16.7%) | 3 (30.0%) | 0 (0.0%) | 1 (16.7%) | 7 (18.9%) | 0.733 |
| Other symptoms | 1 (10.0%) | 2 (33.3%) | 0 (0.0%) | 0 (0.0%) | 1 (16.7%) | 4 (10.8%) | 0.268 |
| **Serology** | | | | | | | |
| Prolactin | 6 (60.0%) | 4 (66.7%) | 6 (60.0%) | 1 (20.0%) | 2 (33.3%) | 19 (51.4%) | 0.418 |
| Growth hormone | 4 (40.0%) | 0 (0.0%) | 1 (10.0%) | 0 (0.0%) | 4 (66.7%) | 9 (24.3%) | 0.019 |
| Adrenocorticotropic hormone | 0 (0.0%) | 1 (16.7%) | 0 (0.0%) | 0 (0.0%) | 3 (50.0%) | 4 (10.8%) | 0.012 |
| Follicle-stimulating hormone/luteinizing hormone | 2 (20.0%) | 0 (0.0%) | 3 (30.0%) | 0 (0.0%) | 1 (16.7%) | 6 (16.2%) | 0.458 |
| Thyroid-stimulating hormone | 0 (0.0%) | 0 (0.0%) | 0 (0.0%) | 0 (0.0%) | 0 (0.0%) | 0 (0.0%) | - |
| No hormone hypersecreting | 1 (10.0%) | 2 (33.3%) | 2 (20.0%) | 2 (40.0%) | 0 (0.0%) | 7 (18.9%) | 0.381 |
| **Radiology (Tumor diameter)** | | | | | | | |
| Giant adenoma (>4 cm) | 0 (0.0%) | 0 (0.0%) | 0 (0.0%) | 0 (0.0%) | 0 (0.0%) | 0 (0.0%) | |
| Macroadenomas (1~4 cm) | 9 (90.0%) | 6 (100.0%) | 10 (100.0%) | 5 (100.0%) | 5 (83.3%) | 35 (94.6%) | |
| Microadenomas (<1 cm) | 1 (10.0%) | 0 (0.0%) | 0 (0.0%) | 0 (0.0%) | 1 (16.7%) | 2 (5.4%) | |
| Unknown | 0 (0.0%) | 0 (0.0%) | 0 (0.0%) | 0 (0.0%) | 0 (0.0%) | 0 (0.0%) | |
| Max tumor diameter(cm) | 1.6±0.5 | 2.4±0.8 | 2.2±0.5 | 2.5±0.1 | 1.7±0.7 | 2.0±0.6 | 0.012 |

Data are n (%), mean±SD, or n (%) as appropriate

PIT1, pituitary-specific transcription factor 1; TPIT, T-box transcription factor TBX19; SF1, steroidogenic factor 1

## Predictive performance of the WSIs-only model on the internal hold-out dataset

We first evaluated the WSIs-only model, with the clinical module disabled. As shown in Fig. 3, the WSIs-only model achieved an overall accuracy of 87.3%, sensitivity of 68.3%, specificity of 92.1%, PPV of 68.3%, NPV of 92.1%, and AUC of 0.905 on the internal hold-out dataset. Performance differed across histological subtypes. The SF1 and plurihormonal subtypes had the highest accuracies, both at 93.3%. SF1 also showed a specificity of 98.0% and the highest PPV among the subtypes at 85.7%. The PIT1 and null-cell subtypes achieved accuracies of 80.0% and 86.7%, respectively. PIT1 had a PPV of 65.2%, whereas the null-cell subtype had a sensitivity of 66.7% and specificity of 91.7%. TPIT had the lowest sensitivity at 53.8%, with a specificity of 91.5%. Detailed results are provided in Supplementary Table S2.

The confusion matrix showed distinct misclassification patterns across subtypes. Plurihormonal tumours were most often misclassified as PIT1 (16.0%). PIT1 cases were misclassified as plurihormonal or SF1 tumours (15.0% each), and as TPIT or null-cell tumours (8.0% each). SF1 cases were mainly misclassified as plurihormonal (22.0%) or PIT1 tumours (11.0%). TPIT cases were most commonly misclassified as null-cell tumours (29.0%), whereas 33.0% of null-cell cases were classified as plurihormonal.

| | Pathomics model | | | | | |
|---|---|---|---|---|---|---|
| | Overall | PIT1 | TPIT | SF1 | Pluri | Null cell |
| Accuracy | 87.3% | 80.0% | 83.3% | 93.3% | 93.3% | 86.7% |
| Sensitivity | 68.3% | 78.9% | 53.8% | 66.7% | 71.4% | 66.7% |
| Specificity | 92.1% | 80.5% | 91.5% | 98.0% | 96.2% | 91.7% |
| PPV | 68.3% | 65.2% | 63.6% | 85.7% | 71.4% | 66.7% |
| NPV | 92.1% | 87.8% | 96.2% | 94.3% | 89.2% | 91.7% |

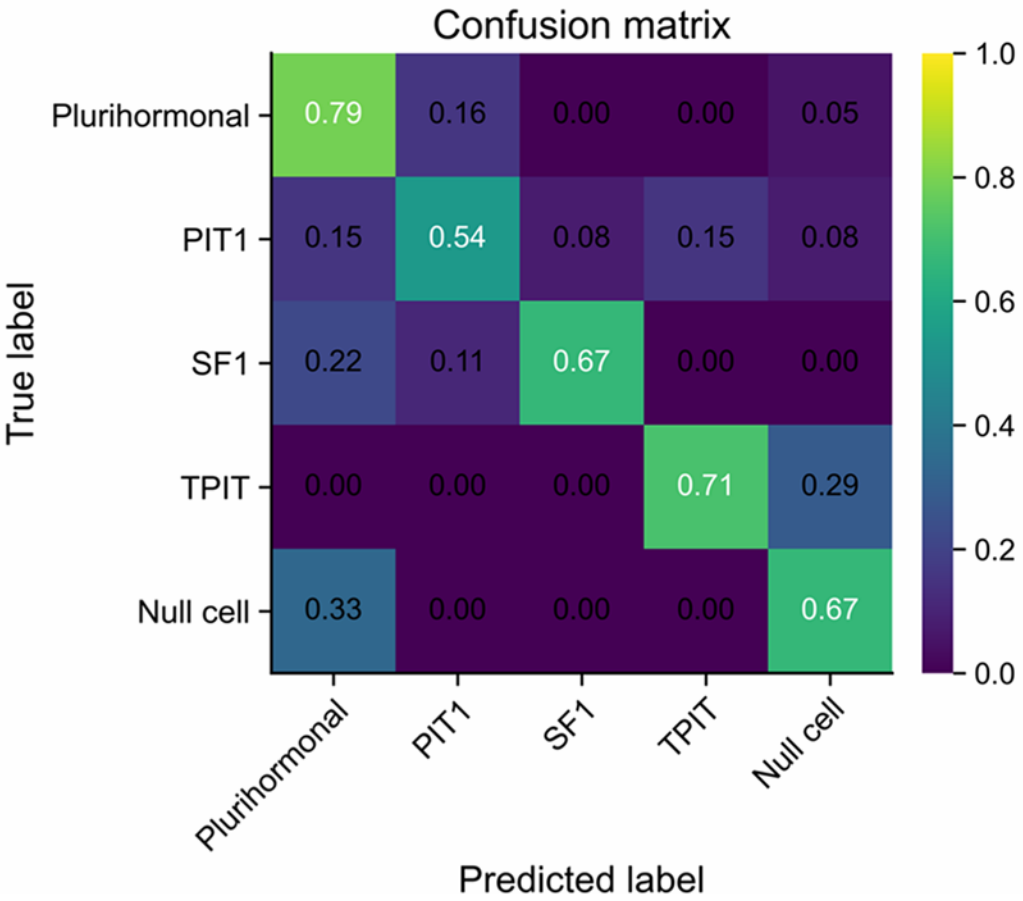

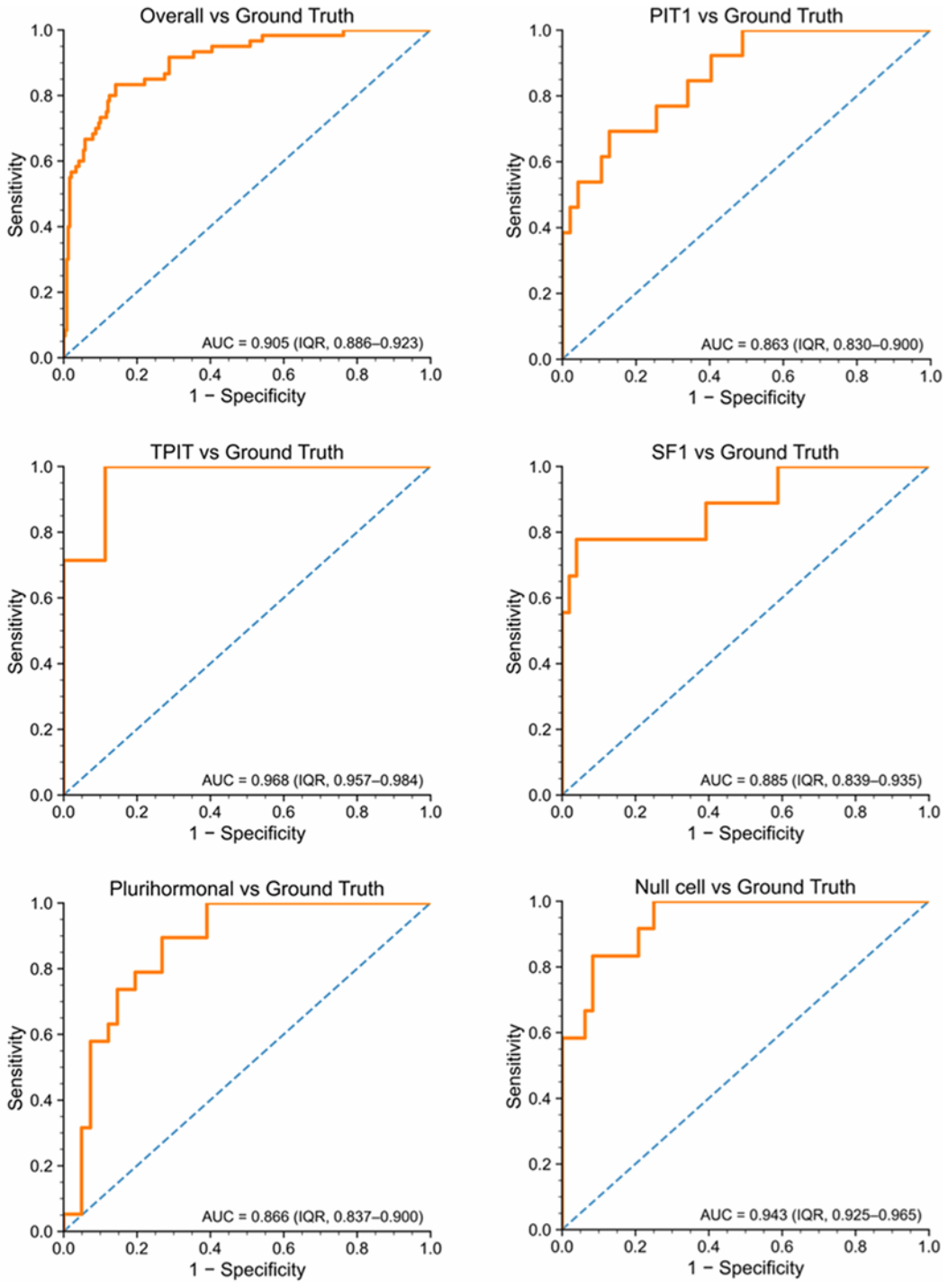

**Fig. 3** Predictive performance of the pathomics model using WSIs on the internal hold-out dataset. The table summarizes the overall and subtype classification performance, including accuracy, sensitivity, specificity, PPV, and NPV. The confusion matrix illustrates the normalized classification results across the five PitNETs subtypes (PIT1, TPIT, SF1, plurihormonal, and null cell). ROC curves are shown the performance of overall and for each subtype classification. AUC with IQR is reported for each ROC analysis. WSIs, whole-slide images; PPV, positive predictive value; NPV, negative predictive value; PitNETs, pituitary neuroendocrine tumors; ROC, receiver operating characteristic; AUC, area under the curve; IQR, interquartile ranges; PIT1, pituitary-specific transcription factor 1; TPIT, T-box transcription factor TBX19; SF1, steroidogenic factor 1

## Predictive performance of the model integrating clinical features and WSIs on the internal hold-out dataset

We next evaluated the model using both clinical features and WSIs on the internal hold-out dataset. As shown in Fig. 4, the WSIs-clinical model achieved an overall accuracy of 91.8%, sensitivity of 79.4%, specificity of 94.9%, PPV of 79.4%, NPV of 94.9%, and AUC of 0.934. The AUC was significantly higher than that of the WSIs-only model (0.905; $P < 0.05$). Accuracy, sensitivity, and specificity increased by 4.5%, 11.1%, and 2.8%, respectively. Performance improved across all histological subtypes. SF1 achieved the highest accuracy (97.1%), with a sensitivity of 89.7% and specificity of 96.4%. The accuracies for plurihormonal, TPIT, PIT1, and null-cell tumours were 95.6%, 89.7%, 83.8%, and 92.6%, respectively. TPIT showed the largest increase in accuracy, from 83.3% to 89.7%, although its sensitivity remained the lowest at 61.5%. PIT1 had a PPV of 66.7%, while null-cell tumours showed a specificity of 96.4% and PPV of 81.8%. Detailed results are provided in Supplementary Table S2.

The confusion matrix showed reduced misclassification rates after incorporating clinical characteristics. Compared with the WSIs-only model, the misdiagnosis of TPIT as null-cell decreased significantly to 9.0%, representing a reduction of approximately 69.0%. The probability of plurihormonal tumours being misclassified as PIT1 decreased to 11.0%, a reduction of 31.3%. For the SF1 subtype, misclassification as plurihormonal decreased to 15.0%, representing a reduction of 31.8%. Similarly, 25.0% of null-cell tumours were misclassified as plurihormonal, 24.2% lower than before. Overall, the confusion matrix showed that incorporating clinical features

| | Pathomics & Clinical model | | | | | |
|---|---|---|---|---|---|---|
| | Overall | PIT1 | TPIT | SF1 | Pluri | Null cell |
| Accuracy | 91.8% | 89.7% | 95.6% | 97.1% | 83.8% | 92.6% |
| Sensitivity | 79.4% | 61.5% | 90.9% | 84.6% | 84.2% | 75.0% |
| Specificity | 94.9% | 96.4% | 96.5% | 100.0% | 83.7% | 96.4% |
| PPV | 79.4% | 80.0% | 83.3% | 100.0% | 66.7% | 81.8% |
| NPV | 94.9% | 91.4% | 98.2% | 96.5% | 93.2% | 94.7% |

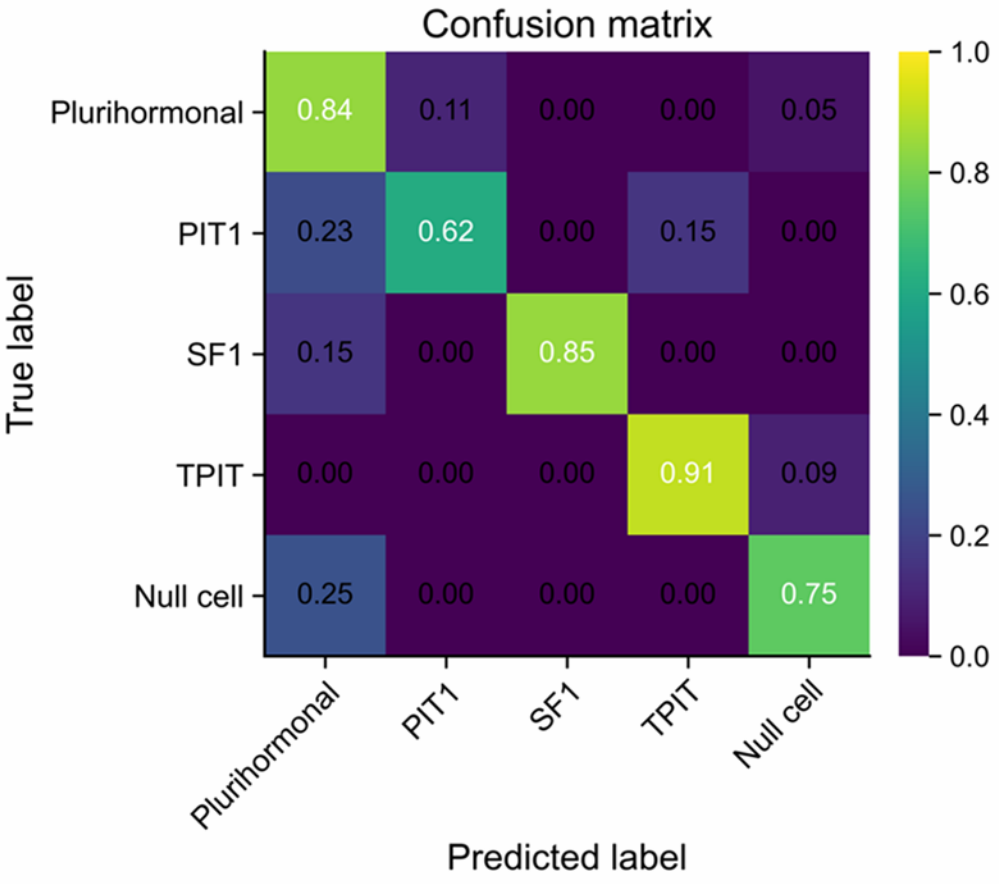

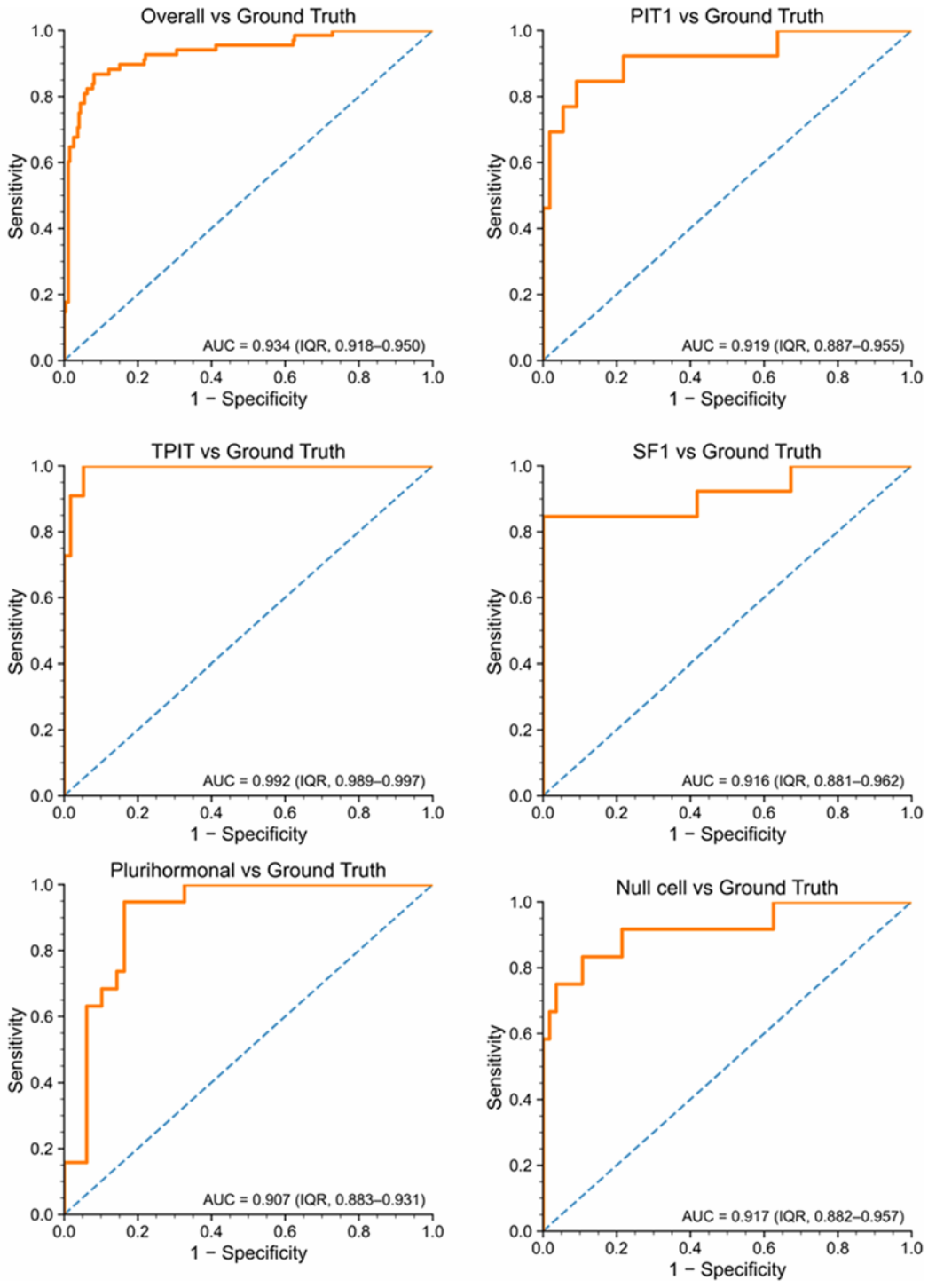

**Fig. 4** Predictive performance of the model with clinical information and WSIs on the internal hold-out dataset. The table summarizes the overall and subtype classification performance, including accuracy, sensitivity, specificity, PPV, and NPV. The confusion matrix illustrates the normalized classification results across the five PitNETs subtypes (PIT1, TPIT, SF1, plurihormonal, and null cell). ROC curves are shown the performance of the overall and each subtype classification. AUC with IQR is reported for each ROC analysis. WSIs, whole-slide images; PPV, positive predictive value; NPV, negative predictive value; PitNETs, pituitary neuroendocrine tumors; ROC, receiver operating characteristic; AUC, area under the curve; IQR, interquartile ranges; PIT1, pituitary-specific transcription factor 1; TPIT, T-box transcription factor TBX19; SF1, steroidogenic factor 1

improved the model’s classification performance, particularly by reducing misclassification between the TPIT and null-cell subtypes.

## Predictive performance of the model on the validation dataset

To assess the generalization ability of model, performance was evaluated on the combined temporal and external validation set. The AUCs did not differ significantly between the internal hold-out set and the temporal and external validation set for either the WSIs-only model ($P = 0.42$) or the model integrating WSIs with clinical features ($P = 0.57$), indicating that both models maintained comparable discriminatory performance across the validation sets.

Figure 5a and b show the performance of the WSIs-only model and the model integrating WSIs with clinical features, respectively. The WSIs-only model achieved an overall accuracy of 84.6% and an AUC of 0.868. Among the subtypes, the plurihormonal subtype had the lowest sensitivity (40.0%), whereas the SF1 subtype achieved the highest sensitivity (83.3%) and AUC (0.956).

Consistent with the findings in the internal holdout-set, the integration of clinical features improved model performance on the combined validation set. Overall accuracy increased from 84.6% to 86.9%, while the AUC increased from 0.868 to 0.901. The difference between the two models (WSIs-only vs. WSIs-clinical) was statistically significant ($P < 0.05$). Sensitivity also increased for several subtypes, including from 58.8% to 70.6%

**a**

| | Pathomics model (Validation dataset) | | | | | |
|---|---|---|---|---|---|---|
| | Overall | PIT1 | TPIT | SF1 | Pluri | Null cell |
| Accuracy | 84.6% | 82.7% | 78.8% | 94.2% | 78.8% | 88.5% |
| Sensitivity | 61.5% | 58.8% | 50.0% | 83.3% | 40.0% | 80.0% |
| Specificity | 90.4% | 94.3% | 84.1% | 97.5% | 88.1% | 89.4% |
| PPV | 61.5% | 83.3% | 36.4% | 90.9% | 44.4% | 44.4% |
| NPV | 90.4% | 82.5% | 90.2% | 95.1% | 86.0% | 97.7% |

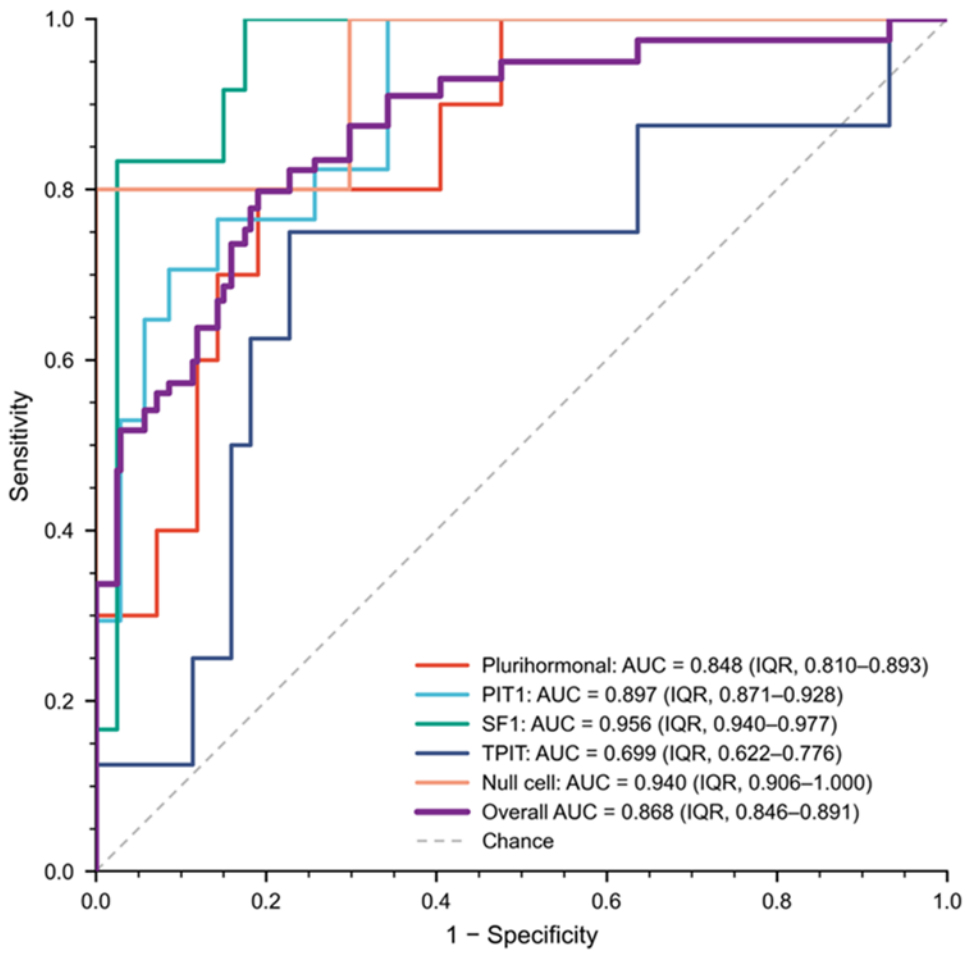

ROC curves of the pathomics model

**b**

| | Pathomics & Clinical model (Validation dataset) | | | | | |
|---|---|---|---|---|---|---|
| | Overall | PIT1 | TPIT | SF1 | Pluri | Null cell |
| Accuracy | 86.9% | 88.5% | 80.8% | 86.5% | 84.6% | 94.2% |
| Sensitivity | 67.3% | 70.6% | 50.0% | 83.3% | 50.0% | 80.0% |
| Specificity | 91.8% | 97.1% | 86.4% | 87.5% | 92.9% | 95.7% |
| PPV | 67.3% | 92.3% | 40.0% | 66.7% | 62.5% | 66.7% |
| NPV | 91.8% | 87.2% | 90.5% | 94.6% | 88.6% | 97.8% |

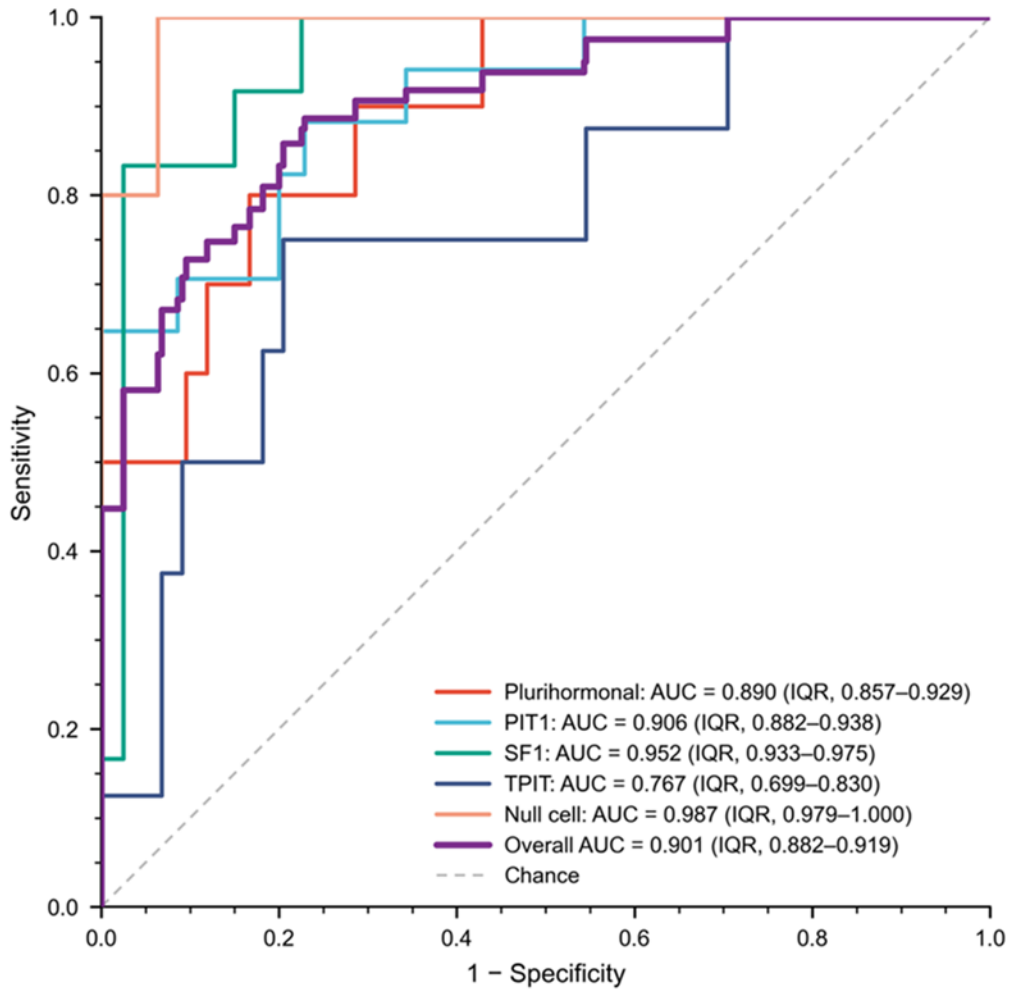

ROC curves of the pathomics–clinical model

**Fig. 5** Performance of the models in the combined temporal and external validation dataset. (**a**) Performance of the WSIs-only model, including accuracy, sensitivity, specificity, PPV, NPV, AUC, and ROC curves. (**b**) Performance of the model with clinical information and WSIs. AUCs with IQRs are reported for the overall and each subtype. WSIs, whole-slide images; PPV, positive predictive value; NPV, negative predictive value; PitNETs, pituitary neuroendocrine tumors; ROC, receiver operating characteristic; AUC, area under the curve; IQR, interquartile ranges; PIT1, pituitary-specific transcription factor 1; TPIT, T-box transcription factor TBX19; SF1, steroidogenic factor 1

for the PIT1 subtype and from 40.0% to 50.0% for the plurihormonal subtype. Detailed results are provided in Supplementary Table S3.

## Ablation studies to evaluate the contribution of clinical features

Ablation experiments were conducted using the model configuration optimized for the integration of WSIs and clinical features. All variants were evaluated on the validation cohort, with detailed results provided in Supplementary Table S1. The complete multimodal model (E2) achieved an AUC of 0.901, compared with 0.855 for the H&E-only model (E0) and 0.840 for the clinical-only model (E1). Among models combining H&E images with individual clinical feature groups, AUCs were 0.887 for endocrine variables (E4), 0.886 for demographic variables (E9), 0.867 for symptoms (E10), 0.865 for non-endocrine variables (E3), and 0.850 for radiological variables (E11). In the feature-removal analyses, AUCs decreased to 0.865 after excluding endocrine variables (E7), 0.867 after excluding symptoms (E6), and 0.869 after excluding demographic variables (E5). Excluding radiological variables had little effect on performance (E8; AUC, 0.902). These results indicate that endocrine, demographic, and symptom-related variables contributed complementary information.

## Interpretability analysis

To elucidate the decision-making rationale of model and enhance its clinical credibility, the study conducted an interpretability analysis on the trained clinically conditional model. Attention-based heatmaps were generated

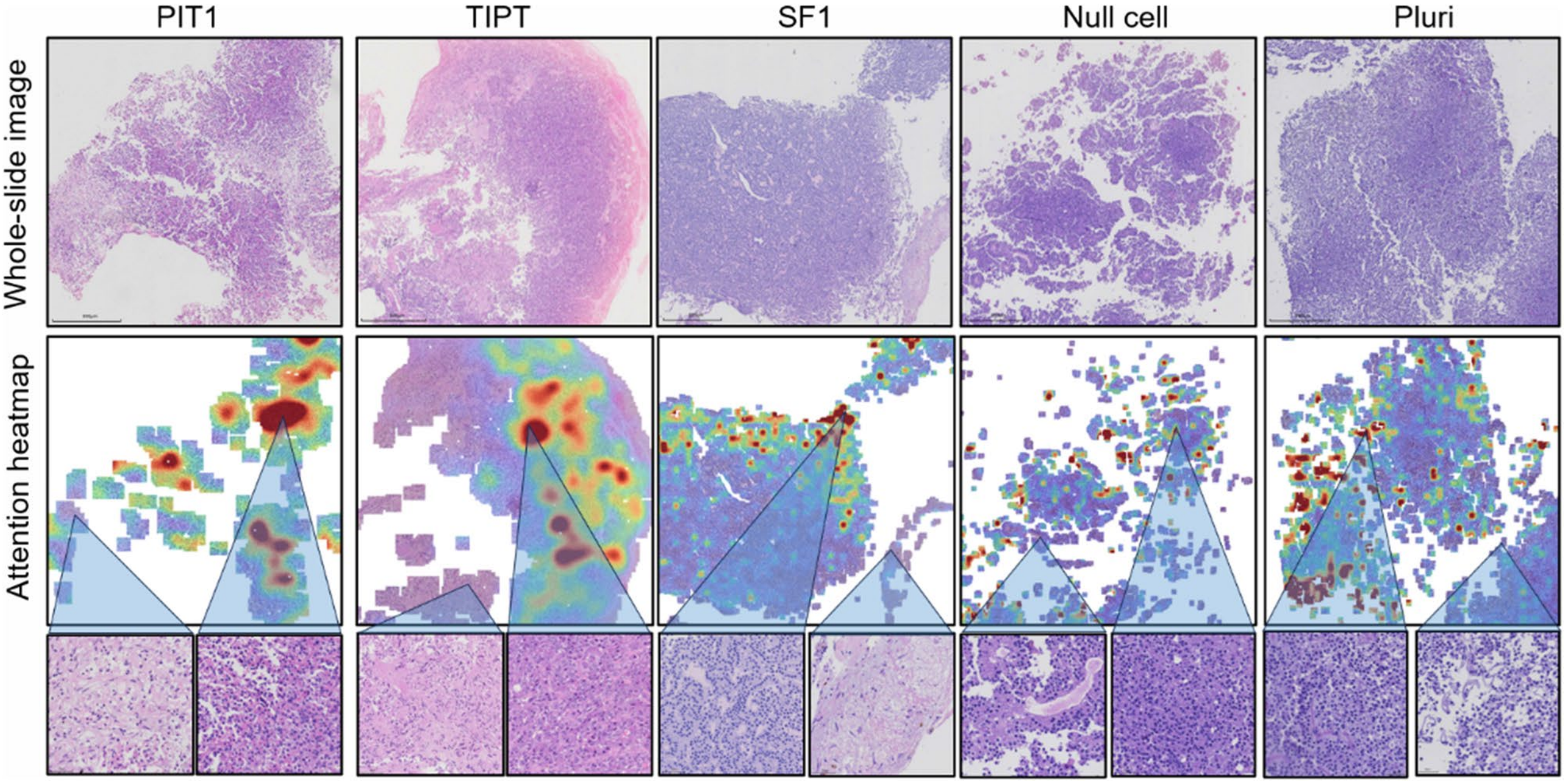

**Fig. 6** Model interpretability analysis. Attention heatmaps overlaid on representative H&E-stained WSIs for each predicted WHO–defined PitNETs subtype. Warm colors indicate regions receiving higher attention during classification. Corresponding high-power field views highlight histomorphological features within selected regions. Panels show representative cases of PIT1-lineage PitNETs, TPIT-lineage PitNETs, null cell tumors, SF1-lineage PitNETs, and plurihormonal tumors. H&E, hematoxylin-eosin; WSIs, whole-slide images; WHO, World Health Organization; PitNETs, pituitary neuroendocrine tumors; PIT1, pituitary-specific transcription factor 1; TPIT, T-box transcription factor TBX19; SF1, steroidogenic factor 1

by projecting the model-derived patch attention weights back onto the whole-slide images for slides predicted as each of the five subtypes, in order to highlight morphologically informative regions. Figure 6 represent the visual heatmaps for the slides predicted as each of the five subtypes. The model’s attention was directed toward distinct features within the tumor parenchyma, such as regions of high nuclear densification and the borders of characteristically arranged cell nests. In contrast, stromal areas, blood vessels, and regions of low cellularity were rendered in cool colors (blue, green), indicating that the model disregarded them. This result suggested a potential association between the model’s predictive performance and biologically meaningful morphological features. The heatmaps for SF1 and Plurihormonal subtypes exhibited highlighted regions with well-defined contours and distinct boundaries, often distributed as cords, sinusoids or solid nests. This was consistent with the cord-like and pseudorosette structures of SF1-lineage tumors, as well as the complex, mixed growth patterns possible in Plurihormonal tumors. This morphological correlation may partly explain the relatively high accuracy and specificity observed in classifying these two subtypes. The heatmap of the PIT1 subtype showed a relatively diffuse and patchy distribution with blurred boundaries. The model needed to integrate features from a broader region to make a determination, which corresponds to its performance characterized by relatively lower classification accuracy and a tendency to be confused with other subtypes. For the TPIT subtype, the heatmap highlighted often appear as small, scattered clusters. This pattern likely corresponded to the atypical, sparse cell groupings characteristic of corticotroph adenomas. In contrast, the heatmap highlights for the Null-cell subtype tended to be more homogeneous and diffuse. In some atypical cases, the heatmap patterns of these two subtypes can be similar. This morphological similarity explains why differentiating between them is particularly challenging for the model and for human pathologists, and it also underscored the importance of integrating clinical data for accurate diagnosis.

## Discussion

In this study, we developed a clinical conditional deep learning model that integrates histopathological WSIs and clinical features for the automated classification of PitNETs. The model followed the latest 2022 WHO Classification of Endocrine and Neuroendocrine Tumors. It not only predicted the three core transcription factor lineages: SF1, PIT1and TPIT, but also further distinguished plurihormonal and null cell subtypes with clear clinical significance. Following the implementation of a PitNETs-specific, two-stage efficient patch selection pipeline, WSIs processing became more streamlined and closely aligned with the histopathological characteristics of PitNETs, thereby achieving greater specificity. Interpretability heatmaps provided preliminary evidence of a correlation between the model’s attention patterns and the morphological features of each subtype. On the internal hold-out dataset, the clinically conditional model achieved an overall accuracy of 91.8% and an AUC of 0.934, outperforming the WSIs-only model (accuracy, 87.3%; AUC, 0.905; $P < 0.05$). On the combined temporal and external validation dataset, the clinically conditional model achieved an overall accuracy of 86.9% and an AUC of 0.901, also surpassing the WSIs-only (accuracy, 84.6%; AUC, 0.868; $P < 0.05$). Despite a small decline in performance on the validation set compared with the internal hold-out set, neither model showed a significant difference in AUC between the two sets (WSI-only, $P = 0.42$; WSI-clinical, $P = 0.57$), supporting their generalizability. The ablation analyses showed that endocrine features contributed to model performance, but no single hormonal variable accounted for the overall predictive value. The higher AUC of the complete multimodal model than those of the WSIs-only and clinical-only variants suggests that improved PitNETs subtype classification arose from complementary information across histopathological images and multiple clinical feature groups. In summary, this study presents an exploratory multimodal framework that integrates H&E-stained WSIs with clinical information to facilitate the subtype prediction of PitNETs. This approach allows for assessment without additional tissue consumption and offers a potentially rapid and cost-effective alternative. While preliminary, these findings suggest that such a framework could help optimize diagnostic workflows and might eventually offer decision-making support, particularly in resource-limited healthcare settings.

The model demonstrated relatively stable predictive performance for the SF1 subtype on both the hold-out and validation datasets. This suggests that for subtypes with typical morphological features and well-defined clinical phenotypes, the model possesses a certain degree of cross-center generalizability. However, the model’s predictive performance for null cell and plurihormonal subtypes remained unstable. Null cell tumors are a diagnosis of exclusion, and their H&E staining typically lacks cytological evidence of specific hormone expression. Plurihormonal tumors, on the other hand, may exhibit mixed or transitional morphological features. Therefore, accurate diagnosis of these two subtypes still relies on immunohistochemical results for confirmation. Without relying on immunohistochemistry as input, it is difficult to accurately capture the decisive molecular phenotypic characteristics from H&E staining alone. Simply fusing routine clinical data is insufficient to fully compensate for the critical molecular information missing from H&E images. Future efforts should focus on integrating digital immunohistochemistry slides or genomic data to construct a more comprehensive multimodal diagnostic system, aiming to further overcome the limitations of morphology-based diagnosis and achieve more precise personalized treatment.

Regarding patch screening methodology, this study proposed an efficient targeted screening strategy. Conventional approaches often employ the same patch selection strategies across different tumor types, such as K-means [45], Top-K scoring methods [46], while overlooking substantial histopathological heterogeneity among tumors. These techniques require feature extraction and iterative clustering on a massive number of patches, which is highly tissue-intensive. Moreover, the features learned represent generic morphological patterns whose relevance to the specific diagnostic task of neuroendocrine tumor classification is indirect and tenuous. This can result in the selection of patches that are not biologically optimal. This study developed a task-oriented patch screening method, which used customized features specific to PitNETs pathology. Each candidate patch was scored against these features, targeting morphological phenotypes associated with tumor subtype discrimination to ensure the selected patches are highly relevant to the pathological task. This strategy aligns patch selection with the biological rationale of tumor subtype diagnosis, thereby improving the quality and representativeness of the image dataset. It provides a more precise and interpretable foundation for data preprocessing in pathology image-based tumor analysis.

Another key innovation of the proposed framework is its integration of two prediction paradigms: a WSIs-only model and a model that combines WSIs with clinical information. Unlike studies that require complete data structures as model input, this research accounts for the incompleteness of real-world clinical information. By incorporating a masking mechanism to simulate missing clinical data during training, the model significantly enhances its robustness and generalizability in clinical settings [47, 48]. During the training phase, this study innovatively introduced a two-Level random Masking strategy to better simulate the scenario of incomplete patient information acquisition in real clinical settings. This masking strategy enables the model to learn to perform effective reasoning with incomplete information. The strategy allows our model to more closely approximate the decision-making patterns of experienced clinicians. It can provide more reliable diagnostic assessments based on all currently available, and potentially incomplete, information, while maintaining reasonable confidence in its judgments.

In previous studies of subtyping for PitNETs, unimodal models based on radiomics or histopathological WSIs have demonstrated their referential value. In a recent study, Wu et al. developed a deep learning-based semi-automated computational framework. This model could directly predict the three lineages (SF1, TPIT, and PIT1) of PitNETs from routine H&E-stained tissue slides. The model achieved an overall accuracy of 95.9% in a prospective validation cohort [18]. We developed a fully automated end-to-end classification pipeline. Unlike semi-automated approaches requiring manual review, our model provides complete WHO subtype predictions directly from input H&E WSIs and clinical information, eliminating the need for human intervention. This not only significantly enhances diagnostic efficiency and reduces workload, but also mitigates inconsistencies arising from interobserver variability. Meanwhile, our model achieved a more detailed classification aligned with clinical decision-making. In accordance with the subtype-based framework of the latest version of the WHO Classification of Endocrine and Neuroendocrine Tumors, our model not only distinguishes between single-hormone lineage tumors but also classifies plurihormonal PitNETs with mixed secretory features and clinically nonfunctioning null cell PitNETs. In accordance with the subtype-based framework of the latest WHO Classification of Endocrine and Neuroendocrine Tumors, it not only distinguishes single-lineage tumors but also classifies multi-lineage plurihormonal PitNETs and clinically nonfunctioning null cell PitNETs. Furthermore, our study integrated patients’ clinical data, such as hormone levels, to furnish the model with biological condition beyond pure morphology, thereby enhancing diagnostic performance. The incorporation of clinical information made the model’s decision-making logic more closely with clinical practice, improving the reliability and interpretability of outcomes while maintaining high accuracy.

Although the model in this study showed accepted performance and clinical relevance in predicting the subtypes of PitNETs, some limitations remained and need to be improved in future work. Firstly, despite the inclusion of WSIs acquired from multiple centers using different scanners, the overall sample size remains limited. The combined external validation dataset comprised only 37 cases from three cohorts, including a small external center with just five cases that lacked cases for two subtypes. Combining these cohorts may have obscured genuine between-center differences in model performance, and the five-case external cohort cannot provide a stable estimate of external validation performance. Therefore, the combined verification results are only regarded as an exploratory analysis. Future studies are warranted to further validate the robustness and generalizability of the proposed model in larger, truly independent, prospective multicenter cohorts. Secondly, the interpretability analysis was based on attention-based heatmaps derived from representative cases. While these visualizations offer illustrative insights and hypothesis-generating value, they cannot fully prove its clinical effectiveness. Nor can they demonstrate that the model is independent of staining characteristics, scanner-specific features, or other non-lesional sources of confounding. Therefore, these preliminary observations need to be confirmed through rigorous quantitative evaluations, prospective multi-scanner validations, and specialized staining normalization experiments. Finally, our model has not yet achieved the prediction of the expression of different hormones in PitNETs. The model primarily classifies tumors based on the expression of transcription factors, which captures the core lineages of the current classification. However, the complete WHO classification requires determining not only the transcription factor lineage but also the expression of hormones, such as gonadotroph, somatotroph, and lactotroph. Consequently, the current model can be utilized as an efficient preliminary screening or stratification tool to narrow the differential diagnostic scope. However, a definitive subtype diagnosis should ultimately be confirmed with immunohistochemical staining for relevant hormones. In the future, we will enlarge the sample size and diversify the datasets to enhance the model’s generalizability. Furthermore, we will focus on developing an integrated model capable of simultaneously predicting transcription factor lineages and hormone expression status, thereby constructing a next-generation AI-assisted diagnostic system fully compliant with WHO criteria.

## Conclusion

In this study, we developed a clinically conditional deep learning framework that integrates H&E WSIs with clinical features to automatically PitNETs according to the 2022 WHO transcription factor based subtyping system. By jointly modeling histomorphological patterns and patient-level clinical information, the framework enables end-to-end, efficient subtype prediction without reliance on extensive immunohistochemical staining.

The main contribution of this work is the integration of pathology-aware image representation learning with clinically conditioned inference. We proposed a PitNETs-specific, two-stage patch selection strategy to identify biologically relevant tumor regions while reducing computational demand, together with a conditional learning design that accounts for missing clinical variables at both the feature and feature-group levels. This design enables the model to accommodate incomplete and heterogeneous clinical records and improves discrimination of morphologically ambiguous subtypes that remain challenging for both image-only models and routine pathological assessment.

Our findings show that integrating clinical information into WSIs-only model can improve predictive performance and reflect routine diagnostic practice. By supporting rapid PitNETs subtype classification from standard H&E-stained slides while preserving tissue for further testing, this approach may be useful where immunohistochemistry is constrained by cost, tissue availability, or laboratory resources. Overall, this study provides an exploratory multimodal framework for clinically informed computational pathology and represents a step towards practical decision support in PitNETs diagnosis.

### Abbreviations

| | |
| --- | --- |
| PitNETs | Pituitary neuroendocrine tumors |
| WHO | World health organization |
| PIT1 | Pituitary-specific transcription factor 1 |
| TPIT | T-box transcription factor TBX19 |
| SF1 | Steroidogenic factor 1 |
| WSIs | Whole slide images |
| H&E | Hematoxylin-eosin |
| PPV | Positive predictive value |
| NPV | Negative predictive value |
| AUC | Area under curve |
| ROC | Receiver operating characteristic |
| IQR | Interquartile ranges |

**Supplementary Information** The online version contains supplementary material available at https://doi.org/10.1186/s12911-026-03918-y.

**Acknowledgements** We thank Southwest Hospital and the Affiliated Traditional Chinese Medicine Hospital of Southwest Medical University for providing cases for this study.

**Author contributions** L.H.Z. and A.P.Z. designed the study concept. A.P.Z. collected and reviewing the data, screened slides and drafted the manuscript. R.L. designed the model and the computational framework, implemented the algorithm, analyzed the data and drafted the manuscript. C.Q.C. contributed to collecting and reviewing the data. X.J.H. designed the model. L.H.Z. and X.H.L. were in charge of overall direction and planning and acquired the funding for the study. All authors contributed to the writing and reviewing of the paper. All authors read and approved the final manuscript.

**Funding** No funding.

**Data availability** The data sets analyzed during the current study are not publicly available because of patient privacy considerations but are available from the corresponding author upon reasonable request. The source code for the deep learning models, including training scripts, pre-trained weights, and usage instructions, is available at https://github.com/Ryan-996/PitNETs.

## Declarations

**Ethics approval and consent to participate** This study was approved by the Ethics Committee of the Army Medical Center of PLA (Daping Hospital) and adhered to the principles of the Declaration of Helsinki (IRB No: 2025-23). The study has been registered with the Chinese Medical Research Registration and Filing System (registration number: MR-50-25-017899, registration date: 2025-03-03). The requirement for informed consent was waived due to the use of de-identified data, in accordance with institutional guidelines and ethical standards.

**Consent for publication** Not applicable.

**Competing interests** The authors declare no competing interests.

## Authors and Affiliations

**Aiping Zheng[1] · Run Lin[2] · Caiqi Chen[1] · Xijin Hua[2] · Hualiang Xiao[1] · Lianhua Zhao[1]**

✉ Hualiang Xiao
dpbl_xhl@tmmu.edu.cn

✉ Lianhua Zhao
zhaolianhua206@tmmu.edu.cn

[1] Department of Pathology, Daping Hospital, Army Medical University, Chongqing 400042, China

[2] Department of Engineering, Faculty of Environment, Science and Economy, University of Exeter, Exeter EX44QF, UK